# From expert elicitation to computable scientific context for connected laboratories

*A Bioanalysis study of durable artifacts for scientific knowledge transfer*

**Luis F. Schachner[1]*, Vinith Thamizhazhagan[2], Sara Tanenbaum[2], John C. Tran[1], Pamela P. F. Chan[1], Mandy Kwong[1], Andy Chang[1], Maureen Beresini[1], Margaret Porter Scott[1]**

[1] Biochemical and Cellular Pharmacology Department, Genentech, Inc., South San Francisco, CA, USA
[2] Computational Sciences Center of Excellence, Genentech, Inc., South San Francisco, CA, USA
* Corresponding author: Luis F. Schachner (schachl1@gene.com)

## Abstract

Scientific organizations routinely ask experts to explain how work is performed, why methods are chosen, which conditions matter, and what can go wrong. These conversations support method development, automation, technology transfer, system design, and laboratory planning. Yet the conversation is temporary, and the documents left behind often preserve only part of what the expert explained. This becomes a consequential limitation in connected laboratories, where an automated workflow may complete—or recover from failure—without retaining enough context to determine whether its output still supports the intended scientific decision.

We asked what more durable, computable artifacts could remain after scientific elicitation. Five complementary Bioanalysis cases examined protocol interpretation, mass-spectrometry method selection, parallel views of one workflow, scientific decision-making, and automation failure and recovery. The cases were intentionally heterogeneous because our aim was to learn what each elicitation interface made visible, not to treat them as experimental replications.

Retained records were normalized toward reviewable scientific assertions while preserving their source, applicability, evidence role, compoundness, and review state. We implemented an assertion ledger to maintain an auditable boundary between what an expert communicated and how that content was subsequently normalized or modeled. Eligible, status-qualified assertions were then projected into a companion knowledge graph and interactive explorer linking scientific purposes, decisions, evidence requirements, workflows, capabilities, failures, observable signals, and provenance. These representations add structure and traversability without upgrading the evidentiary status of the underlying statements.

Across the cases, different elicitation designs exposed complementary forms of scientific context, including method rationale, conditional method choice, evidence-selection guidance, and failure and recovery knowledge. The automation case showed why technical completion is not sufficient evidence of scientific usability: a failure, its signal, the recovery action, and the surviving record may be visible to different observers. We therefore propose a scientific transfer package and operational-validity framework that keep intended work, candidate realization, observed execution, review, and scientific interpretation as separate claims. Together, the assertion ledger, graph companion, and transfer framework provide an initial trust architecture for incorporating expert scientific feedback into connected and self-driving laboratories without making the representation more authoritative than its sources. Future work should test this architecture across a real transfer or execution boundary.

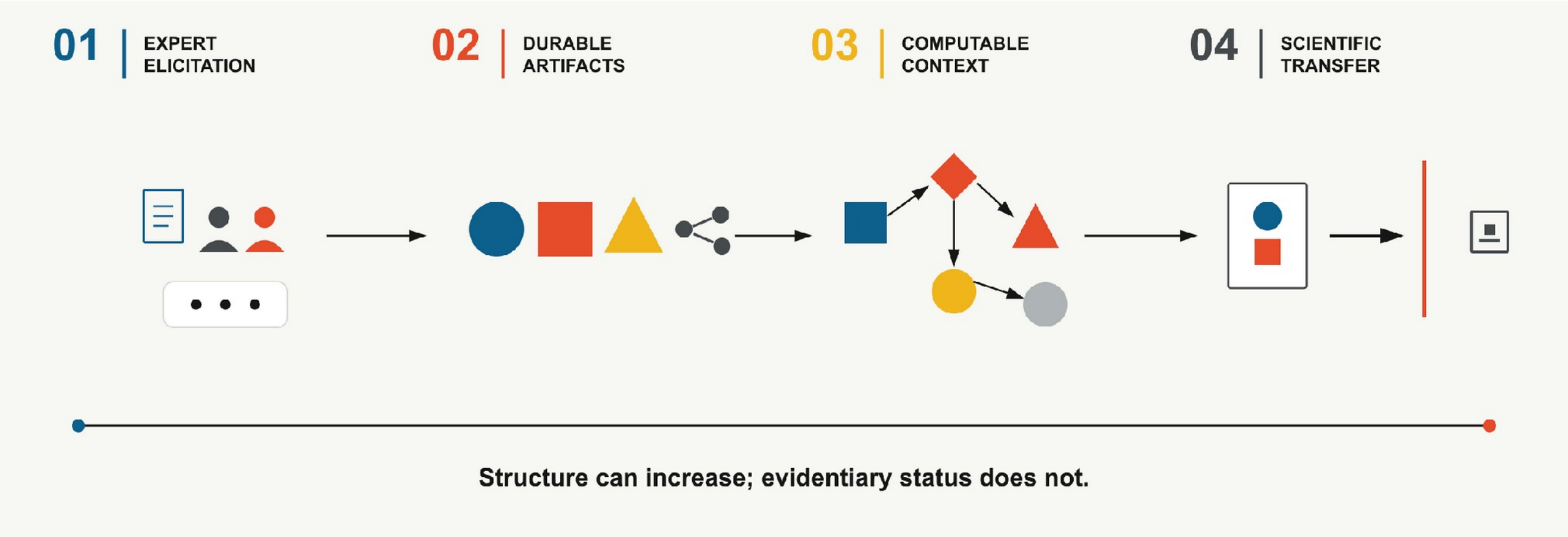

**Graphical abstract.** Expert elicitation can leave durable scientific artifacts that support computable scientific context and scientific transfer.

# 1 Introduction

Scientific work depends on knowledge that is only partly captured in protocols, workbooks, execution systems, and other formal records. Scientists routinely explain why a method works, why a parameter was chosen, when an alternative should be used, what warning signs matter, and how a failure changes interpretation. These explanations can be essential during method transfer, automation, or scientific decision-making, but they often disappear when the conversation ends.

The raw records are still indispensable. The problem is that they do not always explicitly state the scientific propositions another person or system must consider. A protocol may specify a two-hour incubation without saying whether the duration is mechanistically required or simply the best empirical compromise. An execution system may report that a run completed successfully even though an operator recovered from a failure whose scientific consequence was recorded somewhere else.

This gap becomes more consequential as laboratory systems coordinate more work without a scientist continuously observing the instrument. A protocol can tell an automated platform what to do, but it does not by itself tell the platform whether the realized execution can still support the intended scientific decision. We use operational validity for that narrower question: whether the conditions surrounding an execution leave its output scientifically usable for the purpose at hand.

Expert elicitation can bring this context into view. Knowledge-elicitation and cognitive-task-analysis methods use interviews, observations, and scenarios to make expert reasoning more explicit [1-3]. The difficult part comes afterward: how do we preserve what was learned in a form that is traceable, reviewable, and useful to computational systems without turning an explanation, opinion, or experience into stronger evidence than its source supports?

We explored that question through five Bioanalysis cases. We first asked what each elicitation interface made visible. We then asked what should remain after the interview was over. Our answer is a set of four linked artifacts. The scientific asset preserves the retained source. The assertion states what is being claimed. The semantic type records what kind of claim it is. The relationship connects that claim to the decisions, evidence, workflows, capabilities, failures, or other context needed to understand it **(Figure 1)**.

The assertion ledger, a record of the assertions extracted from a source, provides the bridge between source records and semantic modeling. It allows a proposition to remain provisional, ambiguous, excluded, superseded, or compound without changing the original record. Assertions that meet the declared inclusion rules can then be projected into a graph, where their context becomes easier to inspect while provenance, applicability, disagreement, and review state remain visible. Throughout this process, one rule governs the representation: structure can increase, but evidentiary status does not.

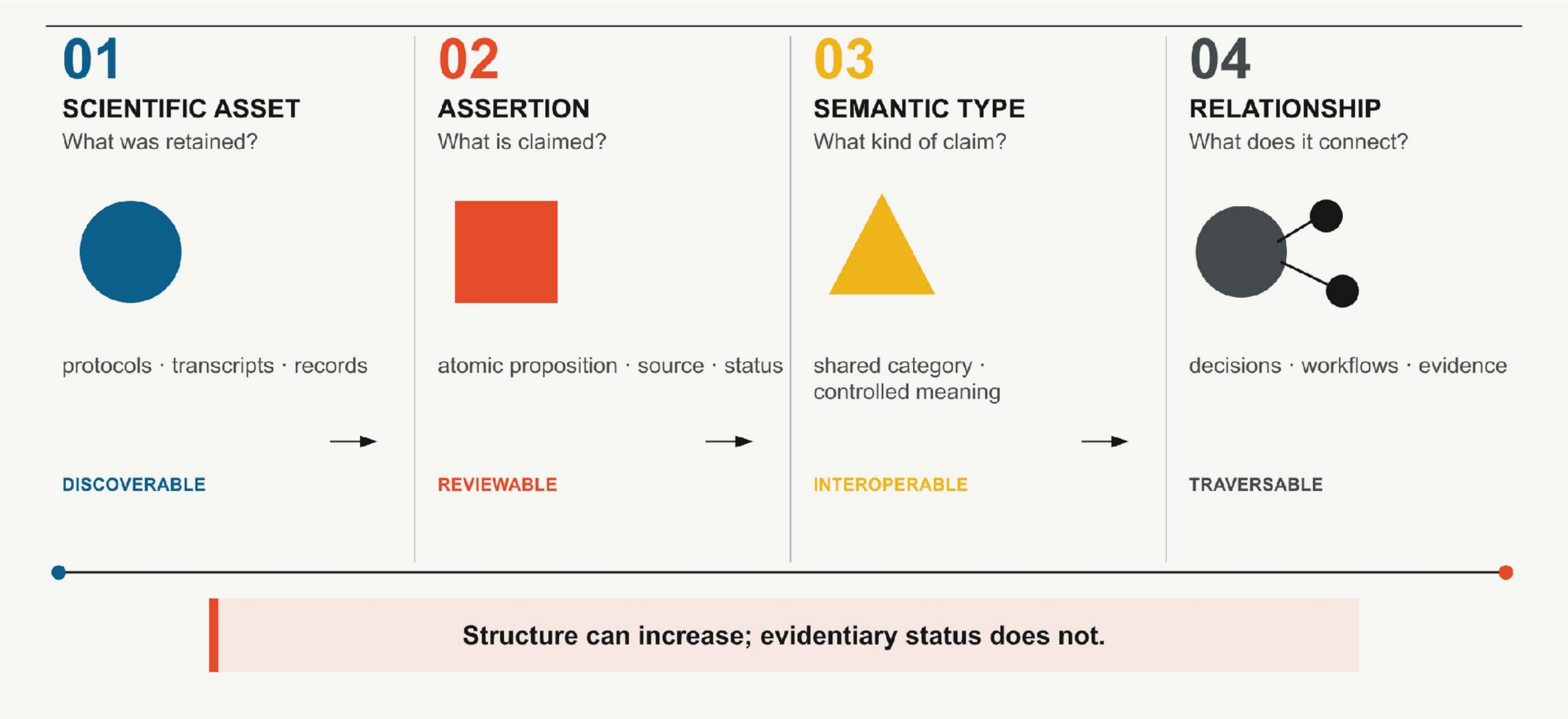

**Figure 1.** Four durable artifacts from scientific elicitation. The scientific asset preserves what was retained; the assertion states what is being claimed; the semantic type identifies the kind of claim; and the relationship makes its context traversable. Increasing structure does not upgrade evidence.

This distinction matters most when work crosses a boundary. A protocol rarely carries every rationale, applicability condition, disagreement, or failure interpretation that a receiving scientist, laboratory, or software system may need. We therefore propose a transfer package containing retained assets, reviewed or status-qualified assertions, shared semantic identities, key relationships, and explicit gaps **(Figure 2)**. The present study develops the package; it does not yet test whether transfer improves.

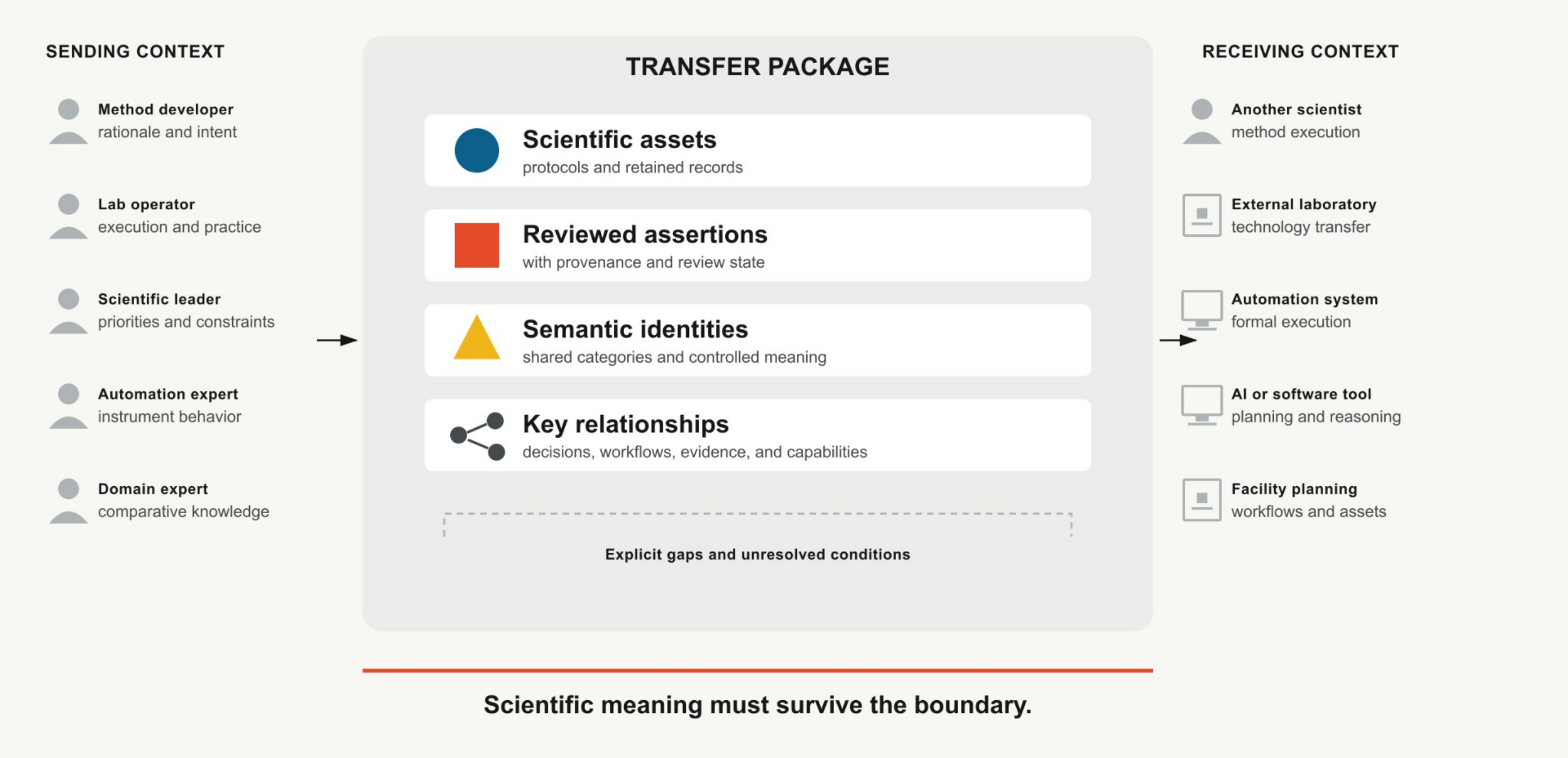

**Figure 2.** Reference model for a scientific transfer package. The package connects assets, assertions, semantic identities, and key relationships while marking unresolved gaps. It is a proposed boundary object, not evidence that the five cases achieved transfer.

# 2 Conceptual framework

## 2.1 From retained records to reviewable assertions

Protocols and laboratory records are designed to preserve instructions and selected events. They are less likely to capture why an expert trusts a step, which alternative was rejected, or how a subtle warning sign changes interpretation. Elicitation can recover these forms of context, but the result depends on what the interviewer asks and what source is placed in front of the participant. Silence in one interview therefore does not show that the participant lacks the knowledge.

Scientific asset-management approaches already provide durable identity, metadata, provenance, and versioning for records and datasets [11-14,16]. We use an assertion ledger as a claim-level companion because a single source passage may contain several scientifically distinct propositions. Each row records the proposition together with its source location, evidence role, applicability, review state, inclusion status, and atomicity information when available. Nanopublications also connect assertions with provenance [15], whereas the ledger is intended for the earlier stage when a proposition may still be provisional, compound, or under review.

Large language model assistants helped apply structured prompts and normalize participant responses in parts of the study. That assistance did not make the output authoritative. The structured result remained a candidate representation until a person reviewed it. When a participant was shown an updated section and asked to correct or confirm it, the confirmation established that the representation captured the participant's intended meaning; it did not independently validate the underlying scientific claim.

## 2.2 Semantic types and graph relationships

Semantic typing gives each assertion a scientific role. It tells a reader whether the assertion concerns a decision, an evidence requirement, a workflow step, a rationale, a failure mode, an observation, or another kind of scientific context. The type does not tell us that the assertion is true. It tells us what kind of proposition is under consideration and helps clarify what evidence would be needed before someone could rely on it.

Where established vocabularies fit the case evidence, we reused them. Ontology for Biomedical Investigations (OBI) and Information Artifact Ontology (IAO) informed the representation of investigations and information artifacts [6,24]; PROV-O informed provenance [4]; and P-PLAN and LabOP supplied patterns for plans and protocol structure [7,8]. Decision Model and Notation (DMN) offered a useful analogy for keeping a decision separate from the information and knowledge used to reach it [5]. The Bioanalysis cases also required local extensions, including evidence requirements, observability, and scientific capability. **Supplementary Figure S2** summarizes these alignments.

The graph connects these objects so that a reader can follow the scientific reasoning across records. A reviewer can move from a decision to the evidence it requires, from that evidence to a workflow that might contribute to it, or from a failure mode to the record that would make the failure visible. Because the graph can be rebuilt from the ledgers and retained assets, it serves as an inspection and transfer view rather than a replacement for the authoritative source systems.

Connected-laboratory platforms already make equipment, operations, workflow structure, scheduling, and execution traceability computable [20-23]. Self-driving laboratories extend this direction by connecting automated experimentation to machine-guided planning in a feedback loop [25]. Our concern is the context around those objects: how can expert-qualified scientific meaning enter such systems without losing its provenance, applicability, review state, or evidentiary boundaries?

An earlier arXiv preprint from the same author group introduced the Protocol Intelligence Co-pilot, a federated graph architecture, and bioanalytical workflow twins [19]. The present study is not an independent-data replication. It reuses portions of that elicitation and source-artifact lineage, most clearly the P001 materials, and adds assertion ledgers, bounded adjudication, a five-case cross-interface analysis, and the durable-artifact and transfer framing used here.

## 2.3 Operational validity and trust in automated laboratories

Operational-validity knowledge describes the conditions needed to judge whether realized work can support its intended scientific use. It includes what must be observed, which deviations matter, where failure signals appear, what recovery changes, which information survives, and when an apparently completed run is no longer interpretable. This knowledge is related to a workflow but is not reducible to the workflow specification.

A trust architecture for automation should therefore keep several claims distinct: the work was intended, locally configured, executed, observed, reviewed, and judged scientifically interpretable. One state cannot be inferred from another. A candidate workflow may lack qualification or local availability; an execution record may show completion without retaining an interruption; and operational recovery may restore instrument function without restoring the evidentiary value of an affected sample.

This distinction complements emerging orchestration representations for self-driving laboratories, which seek portable descriptions of physical and computational work [26]. The present graph does not validate an autonomous laboratory. It provides an inspectable representation of the expert-qualified conditions and evidence boundaries that an orchestration system would need before relying on a result.

# 3 Methods

## 3.1 Study design

The study began as a series of individual and large-scale knowledge elicitation events with dozens of Bioanalysis and Pharmacology scientists, lab managers, directors and automation engineers at Genentech. These participants routinely transfer scientific work to automation platforms, contract-research organizations, software engineers, and other external collaborators. The goal of these events was thus to collectively examine what different expert-elicitation approaches could make visible and what durable value they could leave behind. Five intentionally heterogeneous cases were selected. They were not experimental replicates and were not used to compare expert quality.

| Case | Elicitation interface | Context made visible |
| --- | --- | --- |
| **P001** | Protocol anchored | Instruction and expert rationale |
| **P002** | LC-MS domain interview | Conditional method choice and interpretation limits |
| **P003** | Parallel views of one workflow | Design and operational perspectives |
| **P004** | Director interviews | Decision guidance and authority boundaries |
| **P005** | Failure-oriented automation sessions | Detection, recovery, and surviving records |

P001 used a mature anti-drug-antibody (ADA) ligand-binding assay protocol and workbook. P002 used a liquid-chromatography mass spectrometry (LC-MS) domain interview followed by bounded adjudication. In P003, both participants intentionally selected one LC-MS workflow as shared context; Design and Operational elicitation lenses were then assigned to the sessions. P004 elicited decision knowledge from Bioanalysis directors. P005 used failure-oriented sessions with automation specialists and laboratory managers.

Role-specific prompts for the AI-agent interviewers emphasized different knowledge [19]. Assay protocol-anchored sessions distinguished documented content from interpretation. Design sessions emphasized rationale and alternatives; Operational sessions emphasized sequence, checks, and troubleshooting. Director sessions focused on choices above the protocol level. Automation sessions focused on failure, detection, recovery, and surviving records. These interfaces did not measure everything a participant knew.

Structured representations were returned to participants for correction or confirmation where that workflow was used. Confirmation established fidelity to participant meaning at the structured-representation level, not independent scientific validation. Some source experts and reviewers are also manuscript authors. P002 and one P004 contribution derive from the same individual; recurrence across those cases is therefore not independent corroboration.

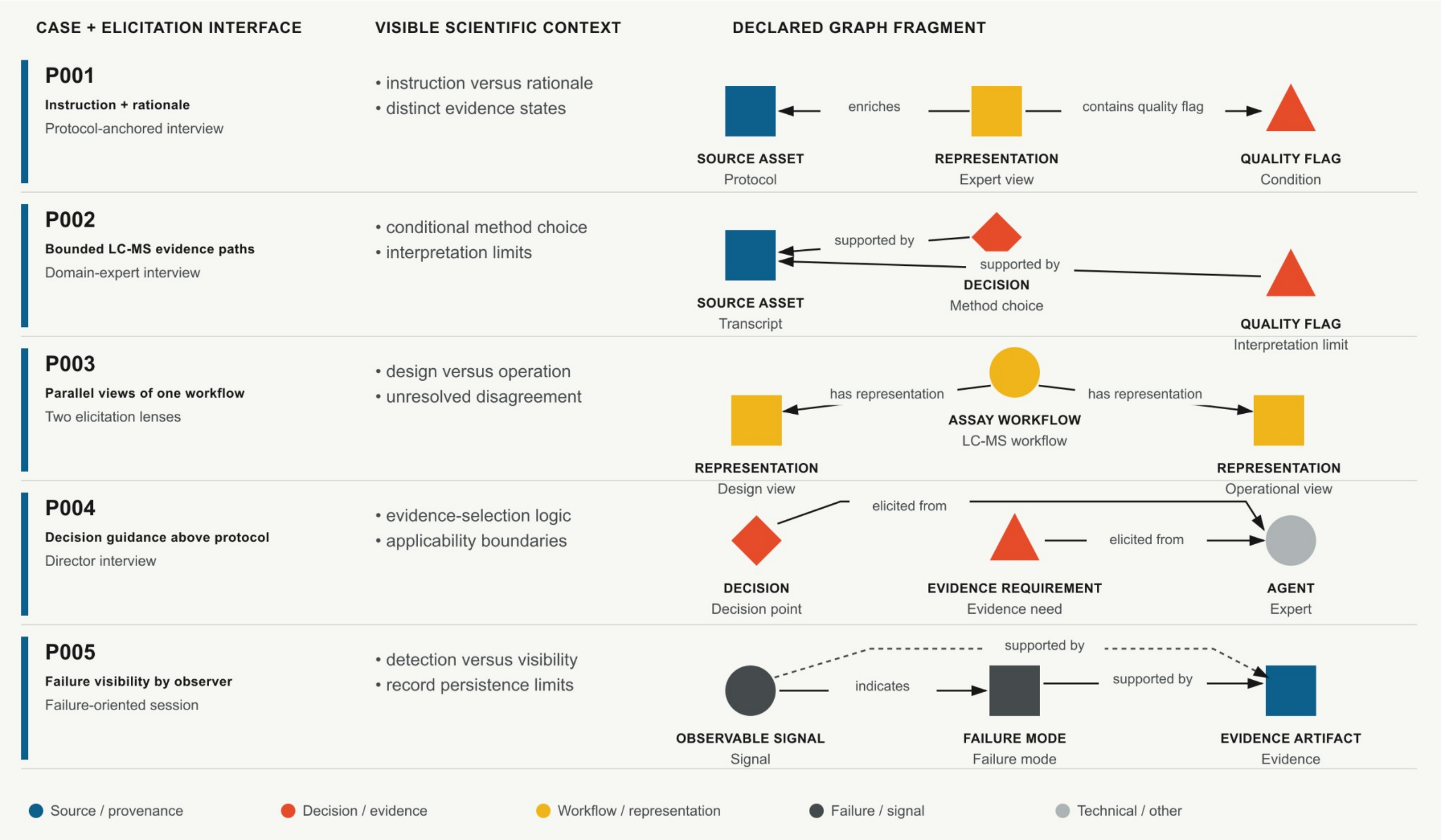

**Figure 3.** Five elicitation designs exposed complementary scientific context. The graph fragments show the kinds of relationships made visible by each interface; omission of other content does not imply absence of knowledge.

## 3.2 Assertion normalization and review

Source artifacts were retained separately from later interpretation. Candidate assertions received stable identifiers in versioned ledgers. Records were normalized toward atomic propositions, but compound passages remained explicit where further decomposition was unsupported or had not been adjudicated. The inherited ledgers populated different fields; a publication schema harmonized concepts without pretending that every source ledger was uniform.

Review of a complete structured output was not treated as review of every later assertion. Selection, normalization, semantic mapping, source-expert review, and independent scientific confirmation were separate transitions. In P002, only a bounded subset was selected for adjudication; the unselected assertions remained unreviewed rather than rejected. **Supplementary Figure S3** preserves that lineage.

Some of the early conversational chats reflecting the agent-mediated interviews had been deleted under the applicable retention policy and were not reconstructed. The evidence base was limited to retained protocols, workbooks, transcripts, structured outputs, ledgers, and review artifacts. This loss reinforces the need to design durable evidence products into elicitation work.

## 3.3 Graph projection and analysis

Eligible content from all five cases was projected into a frozen reference graph containing source artifacts, elicitation activities, workflow representations, selected decision and failure knowledge, and evidence relationships. Versioned loaders and read-only queries generated the graph and figure data. Static checks evaluated identifiers, required properties, relationship endpoints, provenance, and preservation of review state. These checks established structural consistency and traceability, not scientific adequacy.

Operational-validity analysis treated the P005 failure modes, signals, recovery descriptions, and record-visibility statements as standing expert knowledge as opposed to actual realized run events. The analysis asked which observations and retained records would be needed to judge a future execution, while preserving the absence of execution, qualification, configuration, and outcome evidence in the frozen graph.

Cross-case analysis examined which scientific distinctions each interface exposed. Graph counts and semantic profiles describe the saved publication projection rather than the amount or quality of knowledge held by a participant. Figure-source datasets, graph composition, and the evidence-preserving projection process are provided in **Supplementary Figures S1, S4, and S5** and in the companion explorer.

# 4 Results

Five elicitation designs exposed complementary scientific context and are summarized in **Figure 3**.

## 4.1 P001 separated instruction from rationale

P001 shows why a protocol step and its explanation should not be treated as the same kind of knowledge. The case began with a mature plate-based anti-drug-antibody (ADA) assay package whose protocol specified a two-hour sample-drug pre-incubation. During elicitation, the expert explained that the duration was an empirical compromise: it allowed relevant complexes time to form while keeping the assay practical. The instruction and the rationale concern the same step, but they come from different sources and carry different support. The graph therefore keeps them connected without collapsing them into one claim.

The same distinction appears later in the assay. Calculating a sample-to-cutpoint ratio can support a presumptive ADA screening classification, but that classification does not by itself establish confirmed ADA or show that ADA caused an exposure or safety finding. Control behavior, the assay window, cutpoint calculation, and drug tolerance all affect whether the result can be interpreted. Representing those conditions separately makes the boundary of the screening result easier to see.

## 4.2 P002 preserved conditional LC-MS reasoning

P002 addresses a common difficulty in recording expert advice: a recommendation that is sensible in one analytical setting can become misleading when written as a general rule. For biomarker assays, the expert favored direct digestion as a starting strategy when it could meet the scientific requirement, partly because affinity capture can introduce recovery problems and bias. Affinity capture becomes valuable under a different set of conditions, such as measuring a low-concentration analyte in a matrix with a high dynamic range. The durable representation is therefore conditional guidance with an explicit applicability statement, not a universal ranking of methods.

Interpretation required the same care. A discordant peptide may suggest interference, but instability may still be a plausible explanation. Parallelism can show how response behaves across dilution without establishing absolute accuracy. Standard addition can test quantitative behavior, and replicate measurements can characterize repeatability, but neither automatically establishes every aspect of method performance. The graph retains these links at the level of the particular claim each observation can support. **Supplementary Figure S6** shows one selected LC-MS path.

## 4.3 P003 retained parallel views of one workflow

P003 asks what happens when two people describe the same workflow for different purposes. Both participants selected one LC-MS workflow as shared context, but one session used a Design lens and the other used an Operational lens. The Design representation emphasized rationale, assumptions, and alternatives. The Operational representation emphasized sequence, checks, observable conditions, and practical execution. These labels describe the focus of the elicitation, not exclusive professional roles.

The result is one workflow with two representations, rather than two executions or two competing versions of reality. The graph asserts correspondence only where it was reviewed and leaves disagreement visible. For example, scoped accounts of chromatography column choice were retained instead of being forced into one global standard. **Supplementary Figure S7** shows the detailed correspondence structure.

## 4.4 P004 separated guidance from policy

P004 moved above the level of an individual protocol and asked directors how analytical choices are made. Their answers connected scientific purpose, method-selection criteria, evidence needs, applicability boundaries, and practical tradeoffs. For example, a complex matrix may favor a higher-resolution mass-spectrometry route when chemical noise compromises another approach, while sensitivity, reagent availability, transferability, cost, and turnaround time still constrain the choice.

This kind of guidance can be highly useful without being policy. It remains attributed to the person and context from which it came. Organizational policy would require separate evidence of authority, scope, version, and effective period. Keeping those categories apart allows a planning system to explain why a route might be considered without presenting an expert preference as authorization.

## 4.5 P005 exposed the operational-validity problem for automation

P005 shows how an automated workflow can recover operationally while still losing the context needed to evaluate its result. In one scenario, a robot dropped a plate and paused the scheduler. The operator detected the problem, recovered the workflow, marked the step complete so processing could continue, and recorded the affected plate separately. A later consumer who saw only the execution status could therefore see successful completion without seeing the failure that preceded it.

The scenario separates claims that automation systems often compress. The plate transfer was intended; a physical failure occurred in the scenario; an operator observed it; the scheduler was recovered; and the event survived in a separate record. None of those facts alone establishes that the affected result remained scientifically interpretable. The empirical graph represents standing knowledge about FailureMode and ObservableSignal concepts; it is not evidence that a particular failed run actually occurred. **Supplementary Figure S8** preserves the observer and record distinctions.

Operational validity therefore depends on more than fault detection or uptime. An orchestration system must be able to relate the observed condition and recovery history to the scientific decision the result is meant to support. If that relationship is absent, a technically completed workflow may still produce an output whose evidentiary value cannot be assessed.

## 4.6 Elicitation interfaces exposed complementary context

Across the cases, protocol anchoring separated instruction from rationale; a domain interview exposed conditional method choice and interpretation limits; parallel lenses produced complementary workflow perspectives; director interviews exposed decision logic and authority boundaries; and failure-oriented interviews exposed observer-dependent visibility and record persistence. Together, these distinctions connect scientific intent to execution without treating execution as proof that the intended scientific contribution was achieved. The profiles reflect elicitation design, source context, and review rather than differences in expert quality. The semantic-profile comparison appears in **Supplementary Figure S1**.

# 5 Reference model for scientific transfer

Taken together, the cases suggest a path from a scientific need to a possible laboratory contribution. *ScientificPurpose* records why the work matters in the broader scientific context. *ScientificDecision* names the judgment that must be supported. *EvidenceRequirement* describes what evidence would be needed to make that judgment responsibly. *ScientificCapability* describes an ability to generate or interpret a relevant output, while a workflow describes one possible way of realizing that ability. Keeping these concepts separate prevents a workflow or instrument from being mistaken for evidence that the scientific need has been met.

P001 provides the most complete example. The broader purpose is to protect interpretation of exposure and safety findings from confounding by treatment-emergent immunogenicity. Within that purpose sits a more specific decision: could ADA explain the finding? The decision is a normalized paraphrase of participant-written elicitation that was returned to the participant for confirmation. The linked evidence requirement, namely, an interpretable ADA classification, brings together participant-confirmed information about the readout, the downstream decision, drug tolerance, and known limits on interpretation.

That evidence requirement identifies two owner-reviewed partial needs: generating a screening classification and assessing whether the classification is interpretable. The represented plate-based ADA workflow has separate, owner-reviewed candidate routes to those capabilities. Its protocol representation includes the sample-to-cutpoint-ratio calculation and links that step to an absorbance and ratio-calculation capability supplied by a plate-reader class **(Figure 4)**. The path is useful because it shows how the pieces relate while leaving the unproven parts visible.

In this model, *ScientificCapability* means a conditioned ability to produce, transform, characterize, evaluate, or interpret a scientifically meaningful output. The present cases focus on evidence-generating and interpretive outputs. A broader R&D model will also need capabilities that generate materials, molecules, or reagents. In every case, capability remains distinct from the workflow that may realize it, the equipment that may support it, and the qualification or availability needed to use it locally.

The P001 path consequently stops at candidate realization. A real automated execution would require additional evidence for local configuration, qualification, execution, observation, review, and interpretation. Those states are not missing labels to be filled automatically; they are separate claims that require their own records and adjudication.

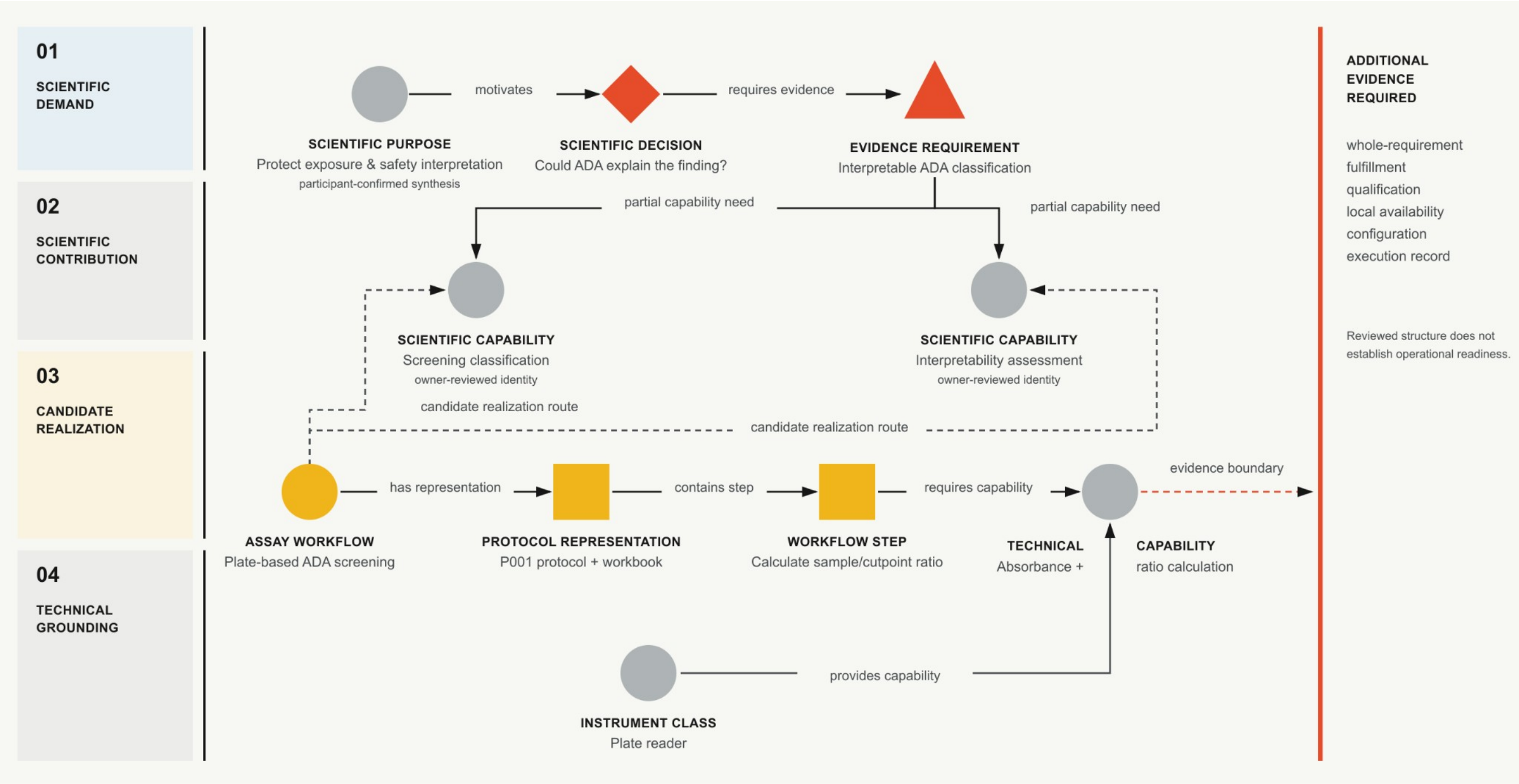

**Figure 4.** P001 scientific-demand-to-candidate-realization path. The ScientificPurpose is a participant-confirmed synthesis; the ScientificDecision is explicit elicited content that was AI-normalized and participant-confirmed; and the EvidenceRequirement is a normalized synthesis from participant-confirmed interpretation and limitation content. The requirement identifies two owner-reviewed partial capability needs. The workflow-to-capability routes remain candidates. Qualification, local availability, configuration, execution, and whole-requirement fulfillment are not established.

# 6 Discussion

## 6.1 Elicitation should leave durable scientific artifacts

Interviews for method development, laboratory systems, automation, facilities, and transfer already influence how scientific work is represented. The question is what remains after the meeting ends. If only the transcript or summary survives, later users must reconstruct the scientific context for themselves. If the conversation is converted too quickly into formal rules, a local explanation may look more general and authoritative than it really is. The assertion ledger offers a middle layer: individual propositions can be reviewed and connected while their source, uncertainty, and scope remain visible.

This approach does not require scientists to document everything. Standing knowledge, such as the rationale for a method choice, may be captured once and linked to several representations. Run-specific information becomes important when an event changes the interpretation of the result. Likewise, an unresolved decision can trigger a focused question instead of a broad request for more documentation. The aim is to preserve the context that changes what someone can responsibly conclude.

## 6.2 Operational validity is a trust problem for automation

As automation expands from individual devices to multi-instrument orchestration, trust cannot rest on a completion flag. A system may finish its schedule, recover from a fault, and preserve every expected data file while still omitting the information needed to judge whether the output can support the scientific decision. The relevant question is not whether automation worked in a general sense, but which claim about the execution is justified by the surviving evidence.

For a self-driving laboratory, expert feedback is therefore more than workflow documentation or training material. It can identify the conditions under which a measurement remains interpretable, the signals that should interrupt a plan, the recovery actions that change evidentiary value, and the points where human review remains necessary. Encoding those distinctions makes them available to planning and monitoring systems without turning expert experience into automatic authorization.

The graph should be understood as a claim-inspection layer within that trust architecture. It can show why a result might be relied upon, which evidence supports that reliance, and where the chain stops. It does not itself certify an instrument, validate a method, or decide that a run is scientifically acceptable.

The companion graph supplied with this manuscript makes this boundary inspectable through an Operational validity view organized around the question, “Can this execution support the scientific decision?” The view juxtaposes P001 intent-to-candidate-realization knowledge with P005 failure-and-visibility knowledge and distinguishes intended, candidate, configured and executed, observable, and scientifically interpretable claims. It is deliberately not a stored cross-case path: the frozen graph contains no realized run population and no run-level acceptance or interpretation judgment. Its purpose is to show both what the representation can connect and where evidence remains absent.

## 6.3 Ledgers and graphs as candidate boundary objects

Scientists, software developers, ontology engineers, automation teams, and reviewers often describe the same work in different ways. An assertion ledger gives them a shared proposition to inspect along with the evidence and review history attached to it. The graph then connects selected propositions across records and makes the missing or unresolved parts easier to find. Together, these artifacts may function as a boundary object: the underlying identity remains stable even when different groups need different views [17]. That possibility is one of the study's main hypotheses, but it was not tested here.

The graph does not need to copy every authoritative record. Protocols, qualification reports, workbooks, and execution logs can remain in the systems that own them. What the graph needs are stable identities, selected scientific meaning, provenance, and links back to the relevant source. Its value should be judged by whether a user can follow those links without losing the qualifications needed for responsible interpretation.

## 6.4 Transfer is the critical next test

Technology-transfer guidance already treats procedures, equipment, documentation, qualification, and retained knowledge as connected concerns [18]. The proposed package adds a way to carry the scientific claims around those materials: why a choice was made, where it applies, what limits interpretation, and which gaps remain unresolved. The next experiment should follow one real workflow across a scientific or execution boundary and ask whether the receiving context can recover those distinctions without silently changing their meaning.

Success would not require perfect agreement or autonomous decision-making. A useful package might prompt a clarification before execution, reveal that two groups use different applicability assumptions, recover a rationale that would otherwise be lost, or show that a failure matters to one downstream decision but not another. Those are observable outcomes through which the proposed representation can be tested.

A transfer study should therefore record who could observe an event, at what phase, through which channel, and in which surviving record. Human-factors research on automation surprise and situation awareness helps frame why these perspectives can diverge [9,10]. The study should then test whether the receiving scientist or system can connect that operational history to the intended scientific decision rather than merely reconstructing the sequence of machine actions.

## 6.5 Implications for connected and self-driving laboratories

The model supports inquiry in both directions. A planner can begin with a scientific decision and ask which laboratory contributions might address its evidence needs. The same planner can begin with represented capabilities and ask which scientific needs they might support. An operational-validity lens adds a third question: after execution, what evidence would justify relying on the result? These are discovery and inspection paths, not statements of authorization or sufficiency. Extending the framework across R&D will require cases from additional modalities and explicit representations of material state, workload, time, infrastructure, handoffs, execution events, and review authority.

# 7 Limitations

This study used five purposively selected Bioanalysis cases with different participants, source materials, prompts, and review states. The cases are not replicates, and their graph profiles do not measure expertise or knowledge prevalence. Some structured representations were participant-confirmed, whereas other assertions received bounded review or remained candidates. P002 and one P004 contribution are not independent because they derive from the same individual.

The graph contains standing knowledge rather than realized run or observation populations. The operational-validity and trust architecture proposed here is therefore a representation hypothesis, not a validated control or assurance system. The broader reference architecture also includes concepts not instantiated by these cases (**Supplementary Figure S9**). The present study did not evaluate actual technology transfer, laboratory execution, autonomous orchestration, AI-agent performance, or enterprise deployment. No receiving laboratory or computational system used the package to reproduce work or judge a realized result.

# 8 Conclusion

Expert elicitation can recover scientific context that protocols and execution records often omit, including rationale, applicability, decision criteria, interpretation limits, failure signals, and recovery consequences. For that context to help with transfer, connected laboratories, automation, or AI-assisted scientific work, it has to survive beyond the conversation in a form that another person or system can inspect.

The five Bioanalysis cases suggest a practical sequence in which the source asset is retained, its propositions are represented in an assertion ledger, semantic identities preserve the current review state, and eligible assertions are connected through graph relationships that retain their provenance. Each step makes the context easier to inspect and reuse, but none makes the underlying evidence stronger.

The next step is a real transfer and execution study. A receiving scientist, laboratory, or computational system should be asked to recover what should be done, why it should be done, where the guidance applies, what happened during execution, what remained observable, and what evidence justifies treating the result as scientifically interpretable. That experiment would test whether the proposed artifacts can function as a scientific boundary object and an evidence-bounded trust layer for increasingly autonomous laboratories.

# Acknowledgments

The authors thank the Bioanalysis and Pharmacology groups within the Biochemical and Cellular Pharmacology Department at Genentech, Inc., for their support, and the domain experts who contributed elicitation sessions and review.

# Declaration of generative AI use

Generative AI tools, including ChatGPT (OpenAI), Claude (Anthropic), and Gemini (Google), were used as research instruments for elicitation and structured extraction and to support manuscript and figure preparation. All scientific claims, interpretations, review decisions, and final content were reviewed by and remain the responsibility of the human authors.

# References

1. Hoffman RR, Shadbolt NR, Burton AM, Klein G. Eliciting knowledge from experts: a methodological analysis. Organizational Behavior and Human Decision Processes. 1995;62(2):129-158. doi:10.1006/obhd.1995.1039.

2. Militello LG, Hutton RJB. Applied cognitive task analysis (ACTA): a practitioner's toolkit for understanding cognitive task demands. Ergonomics. 1998;41(11):1618-1641. doi:10.1080/001401398186108.

3. Brown O, Power N, Gore J. Cognitive task analysis: eliciting expert cognition in context. Organizational Research Methods. 2025;28(3):375-404. doi:10.1177/10944281241271216.

4. World Wide Web Consortium. PROV-O: The PROV Ontology. W3C Recommendation. 2013. https://www.w3.org/TR/prov-o/.

5. Object Management Group. Decision Model and Notation Version 1.6. 2026. https://www.omg.org/spec/DMN/1.6/.

6. Bandrowski A, Brinkman R, Brochhausen M, et al. The Ontology for Biomedical Investigations. PLoS ONE. 2016;11(4):e0154556. doi:10.1371/journal.pone.0154556.

7. Garijo D, Gil Y. The P-PLAN ontology. 2013. https://www.opmw.org/model/p-plan/.

8. Bartley B, Beal J, Rogers M, et al. Building an open representation for biological protocols. ACM Journal on Emerging Technologies in Computing Systems. 2023;19(3):28. doi:10.1145/3604568.

9. Sarter NB, Woods DD. Team play with a powerful and independent agent: operational experiences and automation surprises on the Airbus A-320. Human Factors. 1997;39(4):553-569. doi:10.1518/001872097778667997.

10. Endsley MR. Toward a theory of situation awareness in dynamic systems. Human Factors. 1995;37(1):32-64. doi:10.1518/001872095779049543.

11. Higgins SG, Nogiwa-Valdez AA, Stevens MM. Considerations for implementing electronic laboratory notebooks in an academic research environment. Nature Protocols. 2022;17(2):179-189. doi:10.1038/s41596-021-00645-8.

12. Wilkinson MD, Dumontier M, Aalbersberg IJ, et al. The FAIR Guiding Principles for scientific data management and stewardship. Scientific Data. 2016;3:160018. doi:10.1038/sdata.2016.18.

13. Bugacov A, Czajkowski K, Kesselman C, Kumar A, Schuler RE, Tangmunarunkit H. Experiences with DERIVA: an asset management platform for accelerating eScience. 2017 IEEE 13th International Conference on e-Science. 2017:79-88. doi:10.1109/eScience.2017.20.

14. Soiland-Reyes S, Sefton P, Crosas M, et al. Packaging research artefacts with RO-Crate. Data Science. 2022;5(2):97-138. doi:10.3233/DS-210053.

15. Kuhn T, Chichester C, Krauthammer M, et al. Decentralized provenance-aware publishing with nanopublications. PeerJ Computer Science. 2016;2:e78. doi:10.7717/peerj-cs.78.

16. Schröder M, Staehlke S, Groth P, et al. Structure-based knowledge acquisition from electronic lab notebooks for research data provenance documentation. Journal of Biomedical Semantics. 2022;13:4. doi:10.1186/s13326-021-00257-x.

17. Star SL, Griesemer JR. Institutional ecology, 'translations' and boundary objects: amateurs and professionals in Berkeley's Museum of Vertebrate Zoology, 1907-39. Social Studies of Science. 1989;19(3):387-420. doi:10.1177/030631289019003001.

18. World Health Organization. WHO guidelines on technology transfer in pharmaceutical manufacturing. WHO Technical Report Series No. 1044, Annex 4. 2022. https://www.who.int/publications/m/item/trs1044-annex4.

19. Schachner LF, Thamizhazhagan V, Tanenbaum S, et al. Federated Semantic Knowledge Graphs for Laboratory Workflows: A Structured Expert Elicitation Methodology Demonstrated Through Bioanalytical Workflow Twins. arXiv [Preprint]. 2026;arXiv:2605.23985. doi:10.48550/arXiv.2605.23985.

20. Rihm SD, Tan YR, Ang W, et al. The digital lab manager: Automating research support. SLAS Technology. 2024;29(3):100135. doi:10.1016/j.slast.2024.100135.

21. Kaspersetz L, et al. Management of experimental workflows in robotic cultivation platforms. SLAS Technology. 2024;29(6):100214. doi:10.1016/j.slast.2024.100214.

22. Wolf A, Zsoldos P, Széll K, Galambos P. Towards robotic laboratory automation plug & play: Reference architecture model for robot integration. SLAS Technology. 2024;29(4):100168. doi:10.1016/j.slast.2024.100168.

23. Wang Z, Zhang S, Shao L, et al. GPT-enhanced robotic automation platform with user-friendly instruction framework for versatile applications. SLAS Technology. 2026;38:100418. doi:10.1016/j.slast.2026.100418.

24. Ceusters W. An information artifact ontology perspective on data collections and associated representational artifacts. Studies in Health Technology and Informatics. 2012;180:68-72. doi:10.3233/978-1-61499-101-4-68.

25. Häse F, Roch LM, Aspuru-Guzik A. Next-generation experimentation with self-driving laboratories. Trends in Chemistry. 2019;1(3):282-291. doi:10.1016/j.trechm.2019.02.007.

26. Gottstein W, Blanc A, Feng S, Sutherland BR, Pablo-García S. A foundational representation for an orchestrated lab. Device. 2026;101202. doi:10.1016/j.device.2026.101202.

27. Allotrope Foundation. Allotrope Foundation Ontologies (AFO). Allotrope Framework Technical Reports. https://docs.allotrope.org/.

# Supplementary information

*From expert elicitation to computable scientific context for connected laboratories*

**Luis F. Schachner[1]*, Vinith Thamizhazhagan[2], Sara Tanenbaum[2], John C. Tran[1], Pamela P. F. Chan[1], Mandy Kwong[1], Andy Chang[1], Maureen Beresini[1], Margaret Porter Scott[1]**

## Contents

## Supplementary Figures

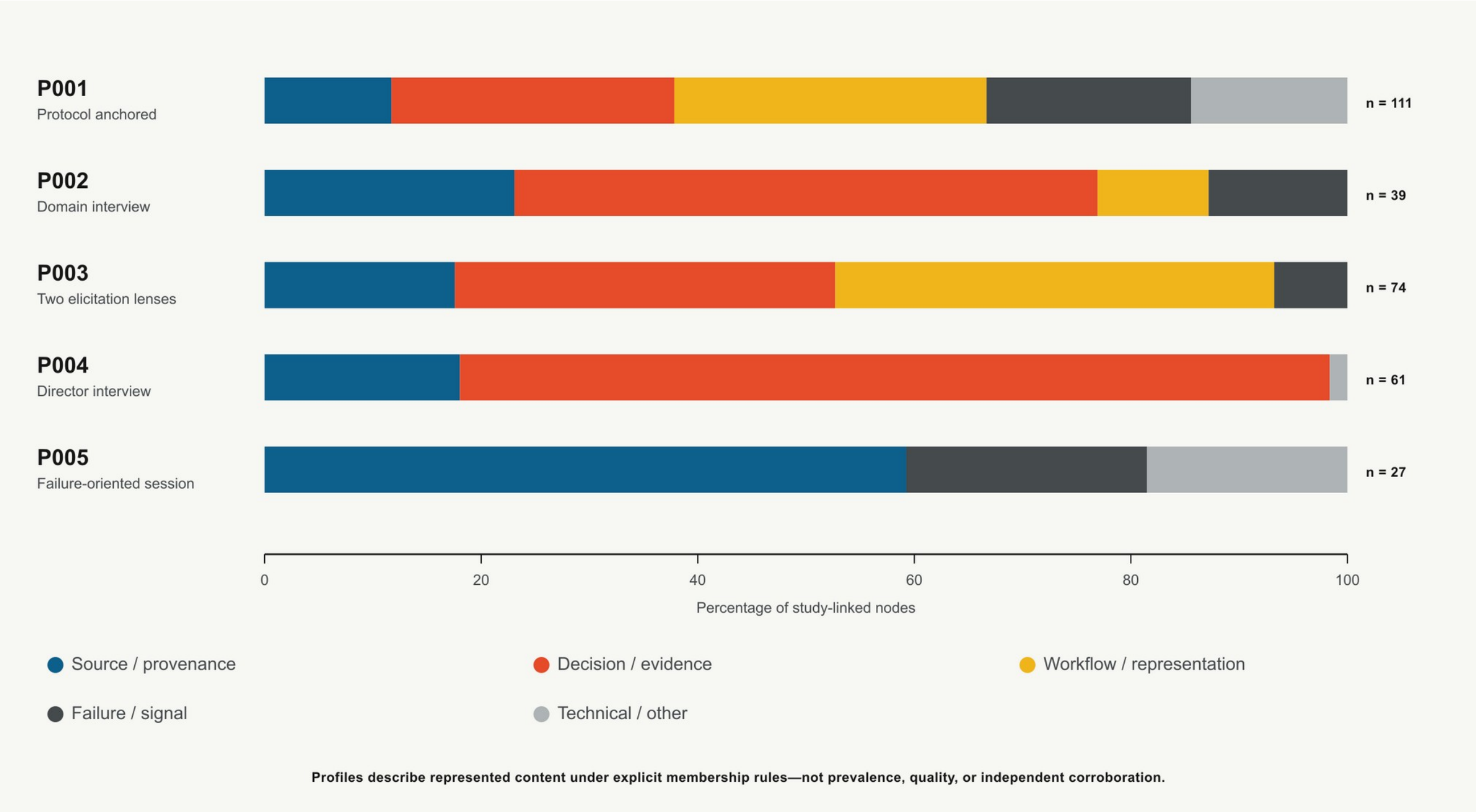

**Supplementary Figure S1.** Study-linked node composition by high-level semantic group. Bars are normalized within each study and absolute node totals are shown at right. The profiles reflect elicitation, source, and modeling choices and are not measures of knowledge prevalence or quality.

| STANDARD OR ONTOLOGY | ROLE IN THIS STUDY | MAPPING STATUS |
| --- | --- | --- |
| **OBI / IAO** | Investigation, assay, and information-artifact vocabulary | reused where definitions fit |
| **PROV-O** | Provenance, derivation, and entity roles | reused |
| **P-PLAN / LabOP** | Plans, protocol representations, and step structure | pattern alignment |
| **AFO** | Analytical-science processes and entities | selected alignment |
| **DMN** | Structural analogy for decisions and reusable criteria | analogy, not equivalence |
| **Local extensions** | Evidence requirements, observability, and scientific capability | study-specific |

**Constructs are reused only where their definitions fit the case evidence.**

**Supplementary Figure S2.** Alignment between selected external ontologies or standards and the local semantic extensions used in this study. Alignment indicates a source of structural vocabulary or analogy, not equivalence or external validation.

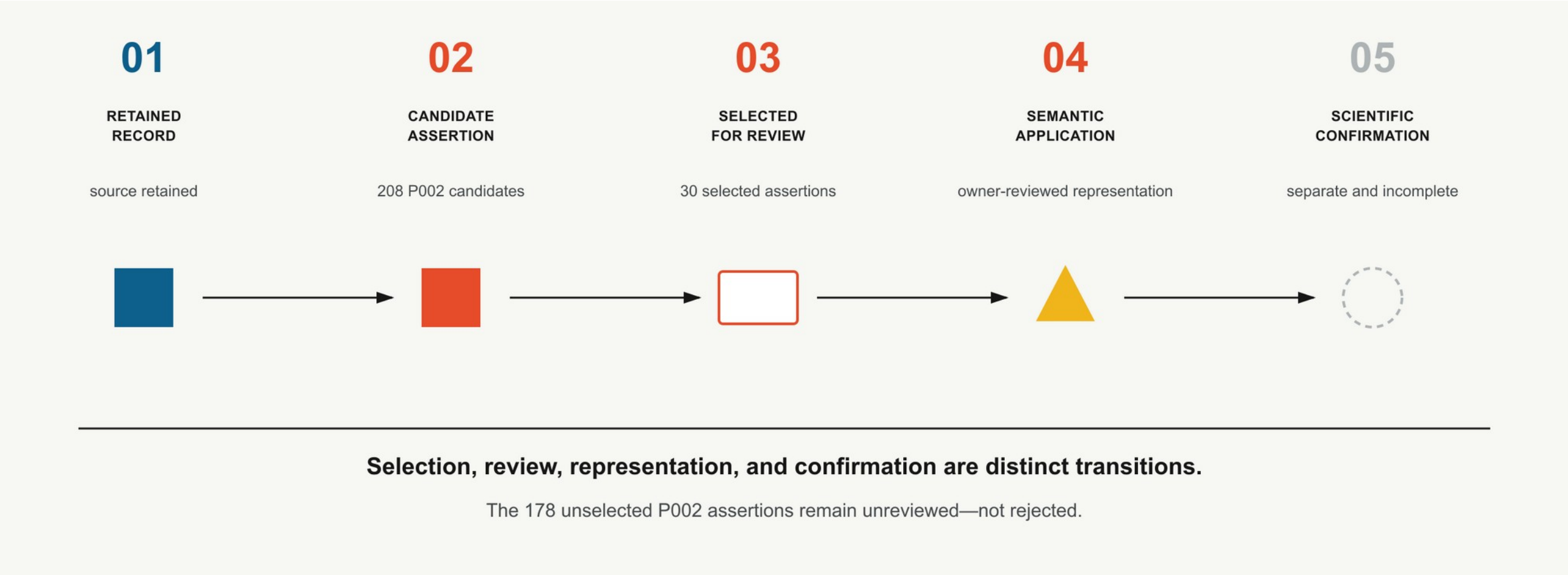

**Supplementary Figure S3.** P002 review lineage. Thirty assertions were selected from 208 candidates for grouped adjudication; the remainder were unselected and not reviewed, not rejected.

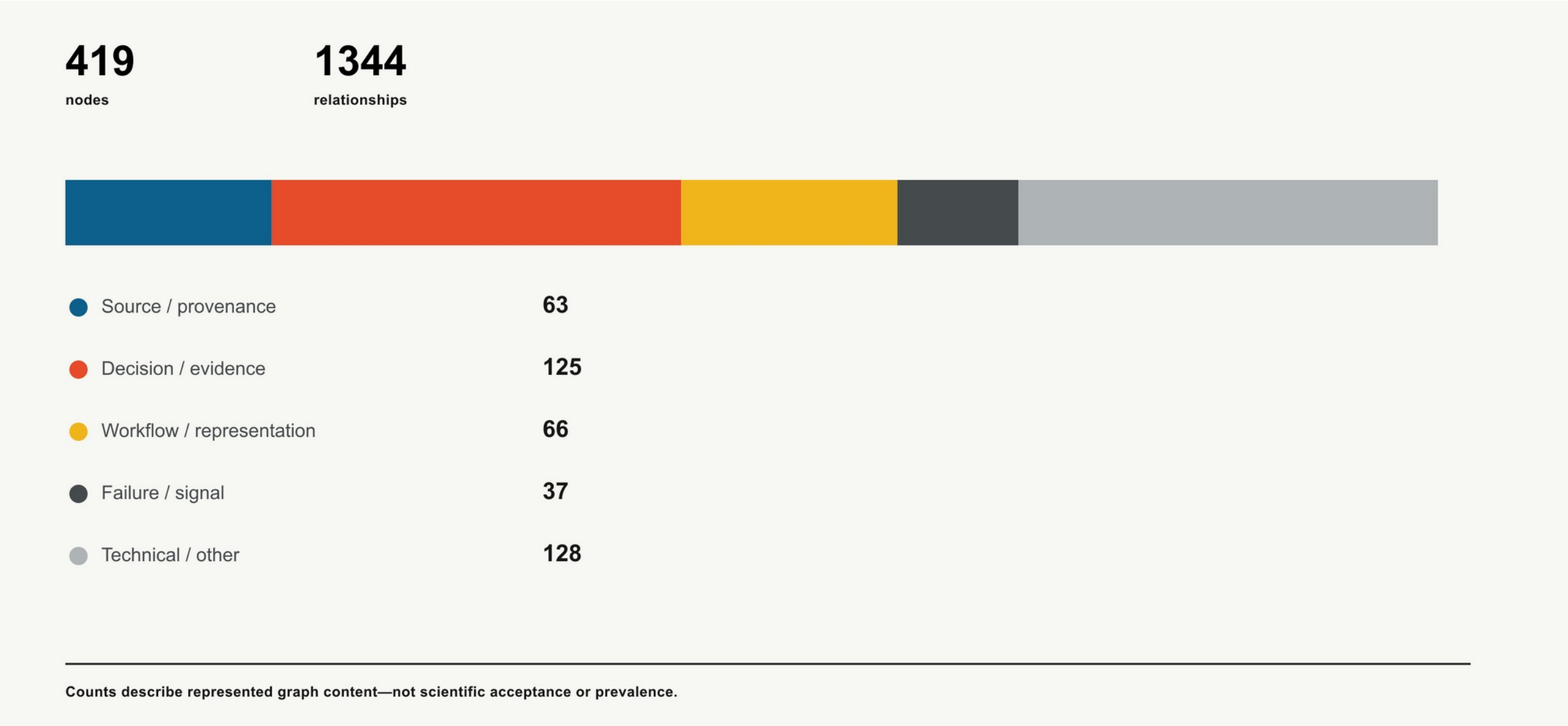

**Supplementary Figure S4.** Frozen publication-graph totals and node composition by high-level semantic family. Counts describe the saved projection and do not measure scientific importance, completeness, or evidence strength.

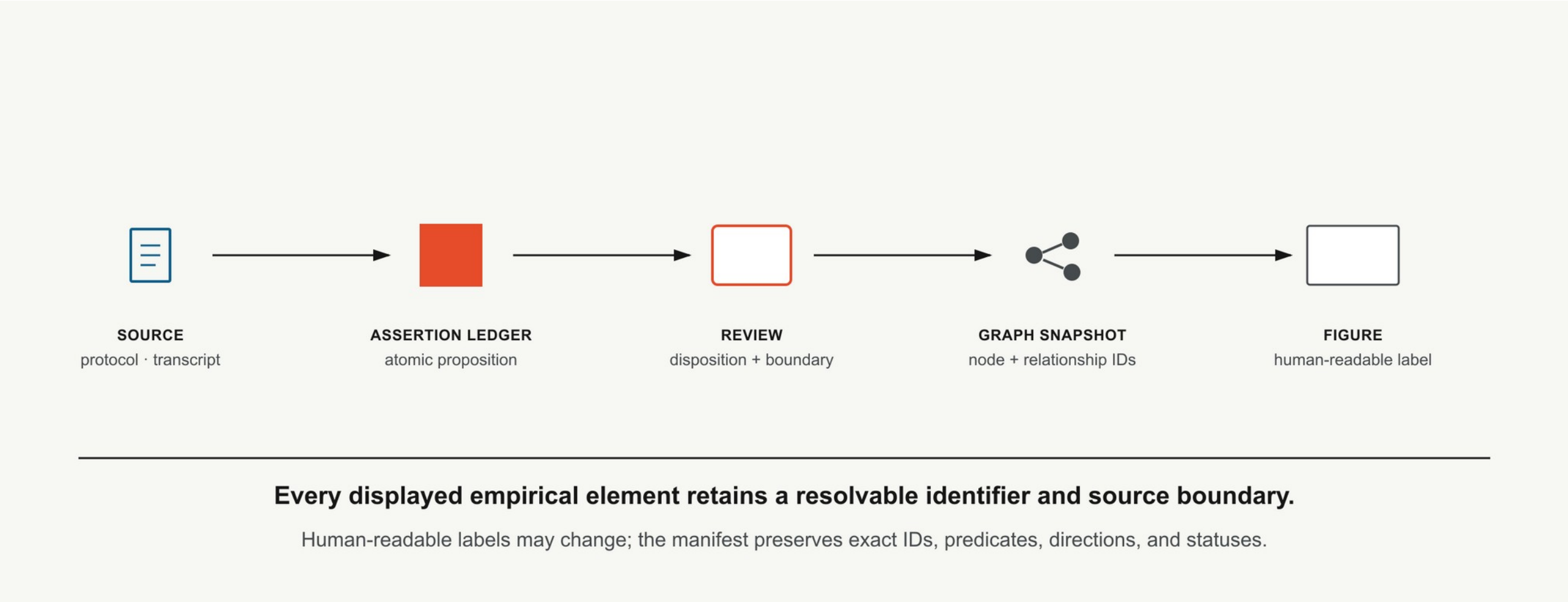

**Supplementary Figure S5.** Provenance and coverage pipeline from retained records to assertions, semantic identities, and graph relationships. Each transition adds structure while preserving source and review boundaries.

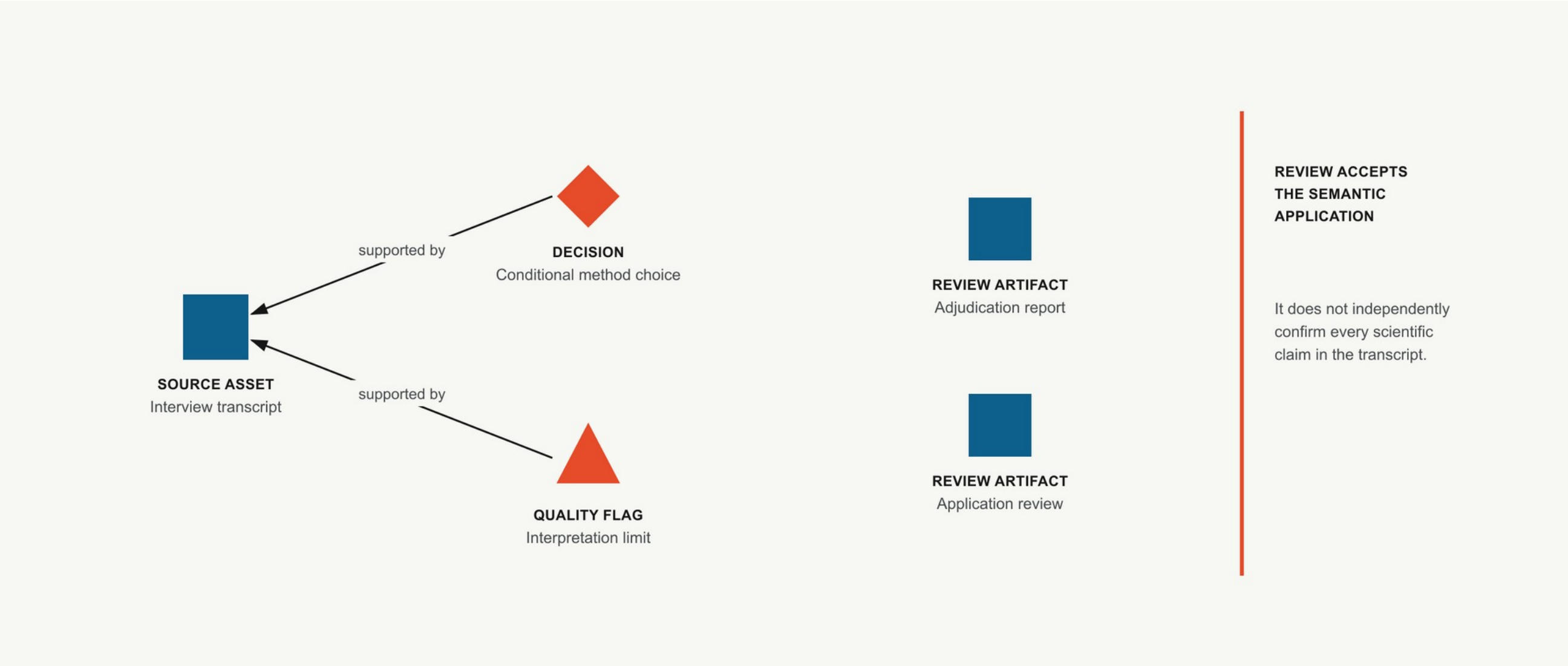

**Supplementary Figure S6.** Selected P002 evidence-linked LC-MS path illustrating how source material, a reviewable assertion, an application decision, an evidence requirement, and applicable workflow context remain connected without collapsing their statuses.

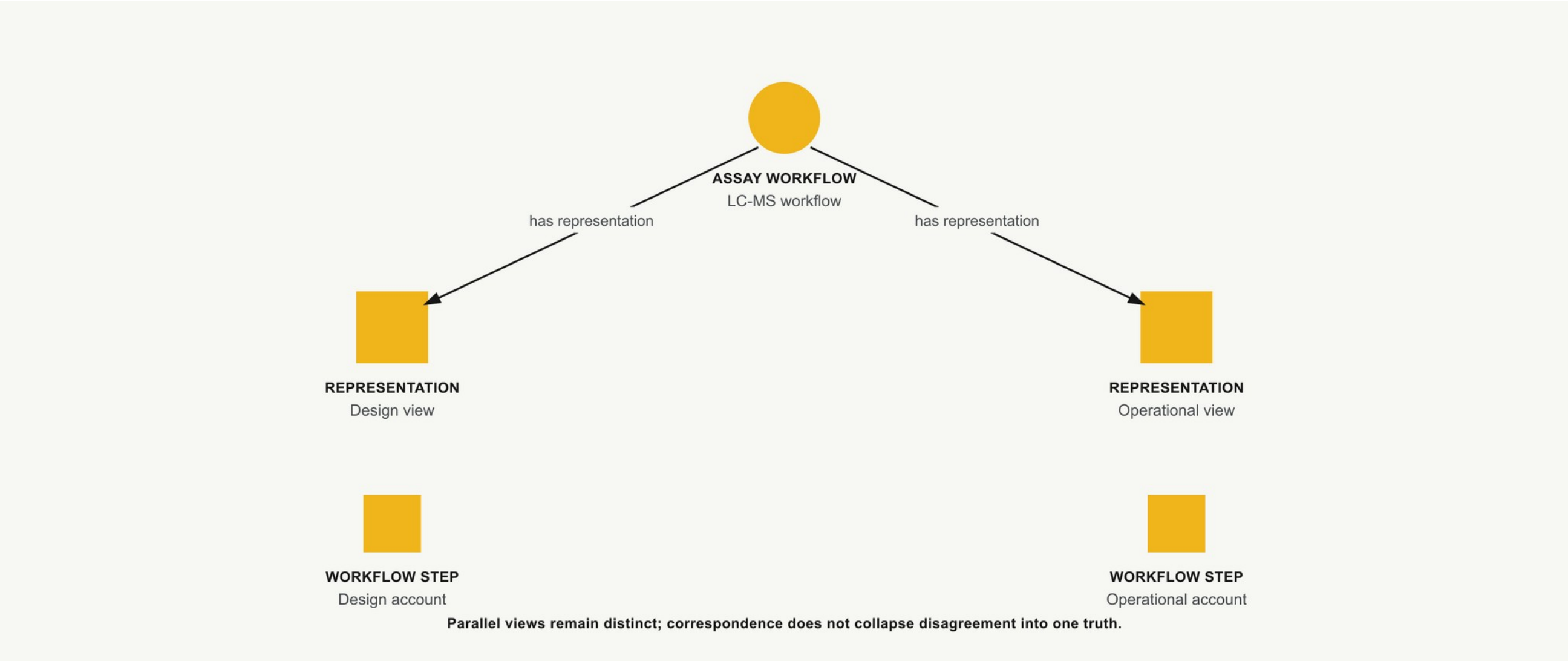

**Supplementary Figure S7.** P003 parallel representations of one workflow. Design and Operational views connect to shared workflow context while preserving perspective and unresolved disagreement.

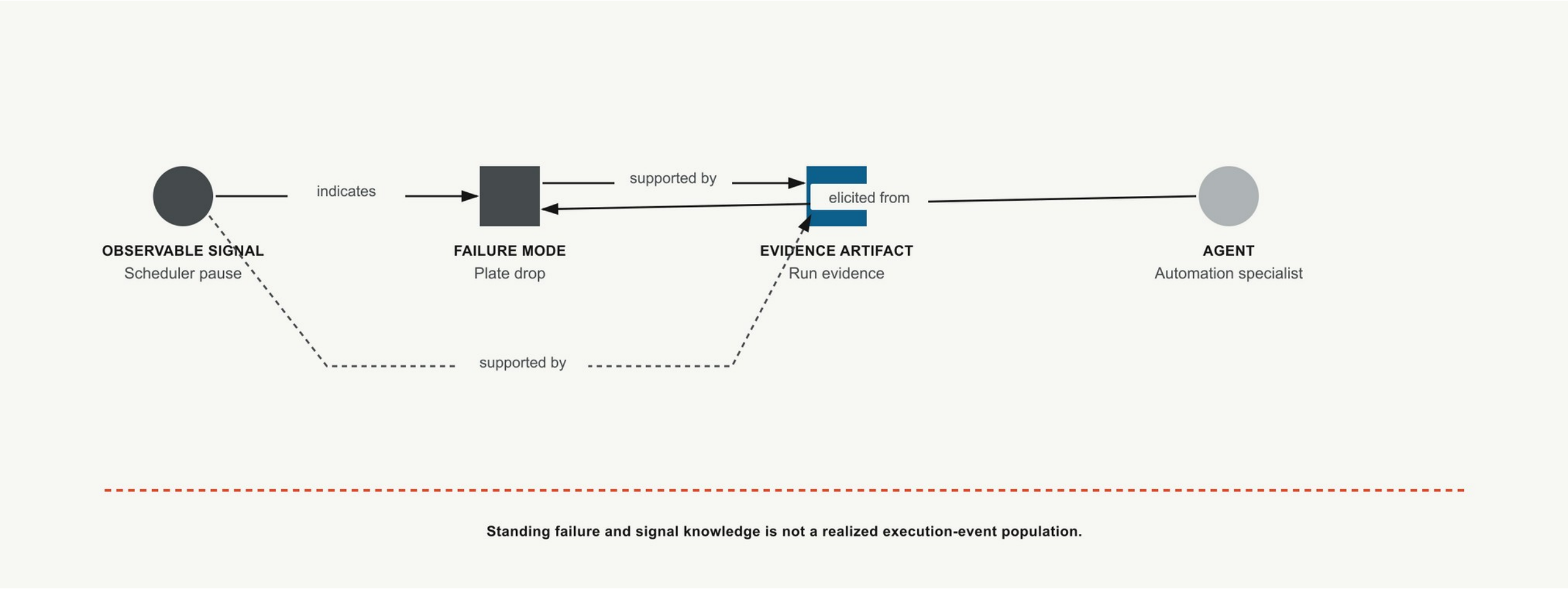

**Supplementary Figure S8.** P005 observability comparison. A detected failure and observable signal can support recovery reasoning; a downstream-only effect leaves the causal condition less visible. Scenario structure does not establish that an event occurred.

| CONCEPT | CANONICAL SNAPSHOT | INTERPRETATION |
| --- | --- | --- |
| **SourceArtifact** | **29** | empirically represented |
| **ScientificDecision** | **10** | empirically represented |
| **EvidenceRequirement** | **15** | empirically represented |
| **AssayWorkflow** | **2** | empirically represented |
| **ProtocolRepresentation** | **6** | empirically represented |
| **ScientificPurpose** | **1** | owner-reviewed semantic identity |
| **ScientificCapability** | **2** | owner-reviewed semantic identity |
| **CapabilityQualification** | **0** | architecture only / missing |
| **ExecutionRecord** | **0** | architecture only / missing |

**Zero means the frozen projection does not instantiate the concept—not scientific impossibility.**

**Supplementary Figure S9.** Population of selected architecture classes in the frozen graph projection. Sparse classes indicate the bounded empirical scope of the current study rather than missing organizational importance.

# Supplementary Methods S1 Condensed elicitation templates

## Release status

These condensed templates preserve the scientific interface used in the study while omitting organization-specific implementation context. They are methodological templates, not copies of the complete internal system prompts. The complete internal prompts remain excluded from the submission package.

## Shared facilitation rules

Establish the participant's relationship to the source or system (SX-G01). Distinguish protocol execution, protocol design, domain leadership, engineering, and operational support. Ask only for knowledge appropriate to that relationship.

Use a source anchor without letting it determine the answer (SX-G02). Begin from a protocol or deidentified representation when one is available. For domain leaders, elicit the participant's native frame before showing the representation.

Ask one question at a time and preserve uncertainty (SX-G03). Do not fill gaps by inference, convert second-hand knowledge into direct observation, or treat an operational explanation as primary-source design rationale. Record missing, context-dependent, and conflicting content explicitly.

Separate response, normalization, confirmation, and semantic mapping (SX-G04). Maintain the sequence: participant response → AI-assisted structured normalization → participant correction or confirmation → later semantic mapping or adjudication.

Return the normalized section for review (SX-G05). After each substantive topic, show the changed structured section and ask the participant to correct it or confirm that it captures what they meant.

## Protocol-anchored scientist

*Use: Begin with a supplied protocol or other stable workflow record. Apply the design-expert extension only when the participant designed the method or has direct design ownership.*

### Orientation

SX-A01 What scientific or operational decision does this assay support?

SX-A02 What would be lost scientifically if the assay were unavailable?

### Protocol reasoning

SX-A03 What prior step makes this step meaningful?

SX-A04 What assumption is this step protecting against?

SX-A05 Before formal analysis, what does a good result look like, and what would make you suspect a problem?

SX-A06 Where are the important design tradeoffs in this workflow?

SX-A07 Which upstream changes can propagate consequences that cannot be recovered later?

### Tacit and counterfactual knowledge

SX-A08 What could change without changing the scientific meaning of the result?

SX-A09 Describe a failure that surprised you. What happened, and how was it recognized?

SX-A10 What would a less experienced scientist be likely to miss here, and why would that matter?

### Design-expert extension

SX-A11 For a new molecule, analyte, or matrix in this assay family, what first determines method selection?

SX-A12 When would an alternative method be preferable, and what conditions would lead you to choose it?

SX-A13 When does this approach stop being appropriate or require redesign?

SX-A14 Which principles transfer to related assay families, and which do not?

### Review step

SX-A15 Here is the structured interpretation of what you described. Does it accurately capture what you meant? Please correct anything that is incomplete, too strong, or context-dependent.

## Director or domain leader

*Use: Elicit domain-level decision logic rather than protocol execution detail. Do not assume that leadership role alone makes a statement independently validated or universally applicable.*

### Native frame

SX-B01 What is this scientific domain fundamentally trying to accomplish, and what makes the problem difficult?

SX-B02 For a new molecule or matrix, what most strongly determines which analytical approach you recommend?

SX-B03  Which classes of problems remain difficult or lack a clear preferred approach?

### Representation review

SX-B04  Does this deidentified representation accurately reflect how the group thinks about the domain?

SX-B05  What is missing from this representation?

SX-B06  What is wrong, incomplete, or only true in a particular context?

### Decision logic

SX-B07  Walk through how an approach is chosen for a new molecule or matrix. What is considered first, next, and after that?

SX-B08  Which approaches are actively avoided, and why?

SX-B09  Where does the current approach break down, and what would be considered instead?

SX-B10  Which principles transfer across assay families, and where does transfer create mistakes or confusion?

### Knowledge gaps

SX-B11  What important scientific knowledge is absent from protocols, procedures, or training materials?

SX-B12  What knowledge is most vulnerable during handoffs between people, laboratories, or programs?

### Review step

SX-B13  Here is the normalized decision-model summary. What should be corrected, narrowed to a context, or left unresolved?

## Automation specialist

*Use: Begin with a deidentified representation of the system landscape. Follow the specialist's evidence into one system or instrument category before moving to another.*

### Landscape orientation

SX-C01  Here is a deidentified representation of the system landscape. What is wrong or missing?

SX-C02  Which elements shown as standalone actually behave as part of a larger system?

SX-C03  Which systems are most reliable and least reliable in practice?

SX-C04  Which instrument categories create the largest troubleshooting burden?

### Failure, recovery, and visibility

SX-C05  What tells you that something has gone wrong?

SX-C06  Where is that signal visible, and to whom?

SX-C07  How is recovery performed, and in what order?

SX-C08  What information or record survives after recovery?

SX-C09  What information is lost or becomes difficult to reconstruct?

SX-C10  How does visibility differ for the operator at the time of the event and for a later consumer of the data or record?

SX-C11  Can the system complete without an error flag yet still produce a scientifically invalid result? If so, how was it detected?

SX-C12  When one component fails, what is the first downstream consequence and what is the last consequence anyone notices?

### Adaptive drill-down

*If the response emphasizes logs, software, or integration, continue with:*

SX-C13  What appears in the log when this failure occurs, and what relevant information does not appear?

SX-C14  What happens elsewhere in the connected system when this component becomes unavailable or reports an error?

*If the response emphasizes recovery or operational behavior, continue with:*

SX-C15  What do people check or do first when this happens?

SX-C16  What recovery action is commonly attempted but ineffective or harmful, and why?

For hybrid responses, ask the signal/log questions first, then follow the recovery sequence. In every branch, retain the distinction between a clean execution signal and a scientifically problematic outcome.

### Review step

SX-C17  Here is the normalized incident and recovery representation. Does it accurately capture the failure, its visible signals, the recovery sequence, and what remained unobserved? Please correct or qualify it.

# Supplementary Table S1 Harmonized assertion-ledger concepts

The publication schema harmonized cross-case concepts without asserting that each inherited ledger populated an identical field. Every concept below remained source-ledger-specific in P001-P005; the companion CSV records the case-level coverage statement.

| Concept | Purpose | P001-P005 coverage |
| --- | --- | --- |
| source_locator | Location of supporting content within the retained source | Source-specific; not uniformly asserted |
| content_role | Role played by the source content | Source-specific; not uniformly asserted |
| normalized_proposition | Reviewable representation of the proposition | Source-specific; not uniformly asserted |
| applicability | Conditions or scope in which the proposition applies | Source-specific; not uniformly asserted |
| review_state | Recorded state of participant, owner, or adjudication review | Source-specific; not uniformly asserted |
| inclusion_status | Disposition for publication projection | Source-specific; not uniformly asserted |
| compound_source_passage | Indicator that the source passage contains multiple claims | Source-specific; not uniformly asserted |
| atomicity_note | Reason further decomposition was unsupported or unresolved | Source-specific; not uniformly asserted |

# Supplementary Note S1 Publication projection and reproducibility

The empirical figures derive from the frozen publication projection containing 419 nodes and 1,344 relationships. Its SHA-256 is 811ef3890eefea0d13184e600d74b0df68d00d15cbcf8cdce8dbca91d543fab5. The submission pass does not mutate the graph, source ledgers, figure-source datasets, review states, scientific dispositions, or figure numbering.

The interactive explorer submitted with this manuscript uses the same frozen graph and adds deterministic operational-validity views. Its cross-case view juxtaposes P001 scientific-demand and candidate-realization knowledge with P005 failure and observability knowledge; it does not create a stored relationship between those cases or establish a realized execution state. Supplementary Figure S1 is the former main-text Figure 4. Existing Supplementary Figures S1-S8 remain renumbered S2-S9 in order of appearance.

The condensed elicitation templates document the scientific interface presented to participants while omitting organization-specific operational, infrastructure, and deployment details. The complete internal system prompts are not reproduced. The packaged companion graph has completed Legal/IP review for journal submission; this document-level clearance does not upgrade any scientific, review, qualification, execution, or record-level publication status preserved in the frozen projection.